\documentclass[sigconf,nonacm]{acmart}
\makeatletter
\let\hyxmp@parse@acmart\relax
\makeatother

\usepackage{amsmath,mathtools}
\usepackage{booktabs}
\usepackage{multirow}
\usepackage{graphicx}
\usepackage{enumitem}
\usepackage[table]{xcolor}

\definecolor{MyRowColor}{HTML}{FDF0E7}

\newtheorem{lemma}{Lemma}

\newcommand{\method}{\textsc{Cupa}}
\newcommand{\E}{\mathbb{E}}
\newcommand{\R}{\mathbb{R}}
\newcommand{\sigmoid}{\operatorname{sigmoid}}
\newcommand{\clip}{\operatorname{clip}}

\begin{document}

\title{\method: Direct Uplift Learning with LLM Counterfactual Profiles for Advertiser Rebate Allocation}

\author{Ke Chen}
\affiliation[obeypunctuation=true]{\institution{Jilin University}, \country{China}}
\email{chenke24@mails.jlu.edu.cn}

\author{Kai Wang}
\affiliation[obeypunctuation=true]{\institution{JD.com}, \country{China}}
\email{wangkai.leo@jd.com}

\author{Boning Xu}
\affiliation[obeypunctuation=true]{\institution{JD.com}, \country{China}}
\email{xuboning@jd.com}

\author{Yi Mao}
\affiliation[obeypunctuation=true]{\institution{JD.com}, \country{China}}
\email{maoyi3@jd.com}

\author{Xin Zhu}
\affiliation[obeypunctuation=true]{\institution{JD.com}, \country{China}}
\email{zhuxin3@jd.com}

\author{Jie He}
\affiliation[obeypunctuation=true]{\institution{JD.com}, \country{China}}
\email{hejie67@jd.com}

\author{Zhangang Lin}
\affiliation[obeypunctuation=true]{\institution{JD.com}, \country{China}}
\email{linzhangang@jd.com}

\author{Ching Law}
\affiliation[obeypunctuation=true]{\institution{JD.com}, \country{China}}
\email{lawching@jd.com}

\author{Xiaosong Han}
\authornote{Corresponding author.}
\affiliation[obeypunctuation=true]{\institution{Jilin University}, \country{China}}
\email{hanxiaosong@jlu.edu.cn}

\renewcommand{\shortauthors}{Chen et al.}

\begin{abstract}
Online platforms widely use incentives to influence user decisions, making uplift modeling an important tool for identifying individuals whose behavior is most likely to change because of an intervention. Existing studies have primarily focused on consumer-facing promotions, such as coupons, discounts, and cashback offers. In contrast, we study a less-explored advertiser-side incentive setting, where an advertising platform encourages advertisers to adopt budget-increase recommendations through pop-up reminders and conditional rebates on advertising expenditure. The resulting decision requires identifying advertisers whose adoption is genuinely
increased by the incentive, rather than those who would adopt naturally, despite sparse outcomes and the fundamental absence of counterfactual feedback.
To address this problem, we propose \method{}, an LLM-augmented uplift learning framework. \method{} introduces a direct post-incentive response--uplift decomposition, which jointly predicts the adoption probability under incentive and the conditional average treatment effect through separate response and uplift heads. This parameterization makes uplift an explicit learning target rather than a noisy difference between independently estimated potential outcomes. To provide supervision for the otherwise unobserved uplift, we use an LLM to reason about each advertiser under incentivized and non-incentivized scenarios and construct paired counterfactual response profiles. We further refine the LLM-induced pairwise preferences using factual residuals from a cross-fitted doubly robust score, producing dense yet behaviorally grounded supervision for the uplift head. We evaluate \method{} on 1,074,601 industrial advertiser-incentive records and further validate it on IHDP, a standard semi-synthetic benchmark with ground-truth treatment effects. \method{} consistently outperforms baselines on industrial uplift prioritization, while achieving the best treatment-effect estimation and ranking performance among the compared methods on IHDP.
\end{abstract}

\ccsdesc[500]{Computing methodologies~Supervised learning by regression}
\ccsdesc[300]{Computing methodologies~Natural language processing}
\ccsdesc[500]{Information systems~Computational advertising}

\keywords{uplift modeling, heterogeneous treatment effects, large language models, causal inference, computational advertising, advertiser incentives}

\maketitle

\section{Introduction}
Online platforms commonly use coupons, discounts, bonuses, or cashback to influence consumer behavior, and uplift modeling has become a standard tool for allocating such incentives to users who are genuinely sensitive to treatment \cite{liu2023efin,he2024rerum,sun2024e3ir,sun2025umlc}. We consider a different, less studied business-to-business setting in computational advertising. The platform recommends that an advertiser raise its advertising budget and may attach a conditional rebate: if the advertiser adopts the recommendation, a fraction of the subsequent advertising spend is returned. The treatment therefore targets the advertiser as a business operator, and the platform must distinguish advertisers who increase budget \emph{because of} the incentive from those who would increase it anyway. This creates a new industrial uplift application in which adoption drives both incremental advertising revenue and response-dependent rebate cost.

Let $\mu_1(x)$ and $\mu_0(x)$ denote the adoption probabilities with and without the incentive, respectively, and let
\begin{equation}
\tau(x)=\mu_1(x)-\mu_0(x)
\end{equation}
be the conditional average treatment effect (CATE), referred to as the \emph{uplift effect} throughout this paper. If adoption yields an estimated incremental advertising value $V(x)$ and triggers rebate $C(x)$, the expected incremental gain is
\begin{equation}
G(x)=\tau(x)V(x)-\mu_1(x)C(x).
\label{eq:profit_intro}
\end{equation}
The decision exposes two quantities with different roles: the post-incentive adoption probability $\mu_1$ determines expected rebate cost, whereas the uplift effect $\tau$ identifies adoption induced by the incentive. Ranking by $\tau$ is central when incentive resources are limited; calibrated $\mu_1$ is additionally useful for cost-aware deployment.

Conventional uplift networks typically estimate two potential-response surfaces and obtain uplift by subtraction, $\hat\tau=\hat\mu_1-\hat\mu_0$ \cite{kunzel2019metalearners,shi2019dragonnet}. This indirect parameterization creates a mismatch in our setting. First, factual losses supervise only the observed response head for each advertiser, leaving the quantity used for targeting without a direct learning signal. Second, when adoption is rare, errors from two outcome heads can dominate their small difference. We therefore begin with a direct, business-aligned decomposition: a \emph{post-incentive response head} predicts $\hat\mu_1$, an \emph{uplift head} predicts $\hat\tau$, and the no-incentive response is derived as $\hat\mu_0=\hat\mu_1-\hat\tau$. The model thus exposes both terms required by Eq.~\eqref{eq:profit_intro} while making uplift an explicit optimization target.

The remaining challenge is how to supervise the uplift head. Each advertiser appears in only one factual world, so neither its uplift value nor its relative uplift order against another advertiser is directly observed. Moreover, adoption feedback is sparse, making
it difficult to recover reliable heterogeneous treatment-effect
signals from factual observations alone. Advertiser records nevertheless contain semantically rich evidence---recent budget utilization, spend and click trajectories, lifecycle attributes, and the current recommendation context---that describes willingness and sensitivity to an intervention. Inspired by recent work showing that LLMs can integrate heterogeneous behavioral evidence and reason over causal chains \cite{zheng2025promind,kiciman2023causal}, we use an LLM to evaluate the same advertiser under paired incentivized and non-incentivized scenarios. This produces a dense counterfactual response profile $(\widetilde\mu_0,\widetilde\mu_1)$ and an induced uplift prior $\widetilde\tau$ for every training instance.

Our key design is not to use the LLM profile in isolation, but to make the generated counterfactual labels effective by combining two complementary sources of information. The LLM provides broad hypothetical coverage over both treatment states; the logged treatment $T$ and adoption outcome $Y$ provide factual behavioral evidence that helps distinguish natural adopters from advertisers whose decisions are changed by the incentive. We integrate them by refining the LLM-induced pairwise preference with relative factual residuals from a cross-fitted doubly robust score. The resulting soft label starts from the LLM-induced uplift preference and receives larger factual corrections on pairs whose uplift order is uncertain. In this way, semantic scenario reasoning and real business feedback jointly supervise the direct uplift head.

We instantiate this idea in \method{} (\textbf{C}ounterfactual \textbf{U}plift \textbf{P}rofiling and preference \textbf{A}lignment). A Transformer unifies temporal sequences, numerical attributes, categorical fields, and recommendation context; the post-incentive response and uplift heads produce pointwise outputs for online serving.

Our main contributions are:
\begin{itemize}[leftmargin=1.2em,itemsep=2pt,topsep=2pt]
    \item \textbf{Direct post-incentive response--uplift decomposition.} We introduce a $\mu_1+\tau$ parameterization that explicitly separates post-incentive adoption from incremental response, avoiding uplift as an incidental difference between two independently learned outcome heads and aligning model outputs with response-dependent rebate decisions.
    \item \textbf{LLM-augmented counterfactual uplift supervision.} We construct paired LLM response profiles for the same advertiser under two treatment scenarios and refine the induced pairwise preferences using factual residuals from a cross-fitted doubly robust score. This mechanism combines semantic counterfactual coverage with observed business feedback to provide dense supervision for the uplift head.
    \item \textbf{Industrial evaluation with complementary public semi-synthetic benchmark.} We formulate advertiser rebate allocation as an uplift problem and conduct a large-scale study on 1,074,601 production records. \method{} substantially improves standard uplift-prioritization metrics over representative meta-learners and industrial deep uplift models. We additionally evaluate on the IHDP semi-synthetic benchmark, where ground-truth treatment effects are available, and observe consistent improvements in both treatment-effect estimation and ranking.
\end{itemize}

\section{Related Work}
\subsection{Industrial Uplift Modeling and Incentive Allocation}
Uplift modeling estimates how an intervention changes an individual's response and has been widely studied for online marketing. Classical meta-learners estimate potential-response surfaces with reusable supervised models \cite{kunzel2019metalearners,nie2021rlearner,kennedy2023dr}, while Causal Forest, CFRNet, and DragonNet learn heterogeneous effects through trees or neural representations \cite{wager2018causalforest,shalit2017cfr,shi2019dragonnet}. Industrial methods further model complex treatment and context interactions. EFIN explicitly decomposes natural response and treatment-aware feature interactions for coupon or discount allocation \cite{liu2023efin}; ECUP models uplift across impression, click, and conversion chains \cite{huang2024ecup}; UMLC introduces context grouping and user--context interaction for real-time incentives \cite{sun2025umlc}; and RERUM extends conversion uplift to continuous revenue responses with explicit rankability optimization \cite{he2024rerum}.

Most of these systems formulate treatment on the consumer side, such as issuing coupons, discounts, bonuses, or cashback to users. Cost-aware studies then optimize incentive allocation under ROI or budget constraints \cite{goldenberg2020freelunch,albert2022promotions,proenca2023ipc,sun2024e3ir}. Merchant-side uplift has received comparatively less attention. TSCAN studies treatment-effect estimation for online merchant business diagnosis and directly models merchant uplift in a context-aware two-stage framework \cite{zhang2026tscan}, but it does not address conditional advertising-spend rebates. Our work focuses on this advertiser-side setting: the platform incentivizes a business advertiser to increase ad budget and pays a rebate only after adoption. This setting makes post-incentive response and uplift effect jointly relevant to the final decision.

\subsection{Direct Uplift and Treatment-Effect Ranking}
Many downstream decisions care primarily about prioritizing individuals by treatment effect. Treatment-effect ranking methods optimize this objective directly instead of first recovering exact CATE magnitudes. Recent work studies ranking through tree objectives, plug-in learning-to-rank, and pairwise orthogonal learning \cite{kamran2024ranking,vanderschueren2024metalearners,arno2026ranklearner}. Rank-Learner shows that full CATE regression solves a stronger problem than necessary for pure prioritization and derives a Neyman-orthogonal pairwise objective from observational data \cite{arno2026ranklearner}. In parallel, industrial models such as EFIN and RERUM add direct treatment-interaction or ranking objectives because factual response regression alone does not necessarily produce accurate uplift ordering \cite{liu2023efin,he2024rerum}.

Our method is related to both directions but differs in supervision. We explicitly parameterize the uplift effect and use an LLM-generated paired response profile to provide counterfactual structure unavailable in factual labels. The observed treatment and response are then incorporated through residuals from a cross-fitted doubly robust score to refine the LLM-induced pairwise preference. Thus, the ranking objective is not merely applied after CATE estimation; it is the mechanism that distills semantic counterfactual profiles together with factual business evidence into the direct uplift head.

\subsection{LLMs for Behavioral and Causal Reasoning}
LLMs have demonstrated strong in-context, chain-of-thought, and structured reasoning abilities \cite{wei2022cot,kojima2022zeroshot}. Their semantic knowledge makes them useful when raw records describe human decisions through heterogeneous textual, categorical, and numerical evidence. ProMind-LLM, for example, integrates subjective mental records with objective sensor behavior and uses causal chain-of-thought reasoning to infer latent mental-risk states more robustly and interpretably \cite{zheng2025promind}. Broader studies also investigate LLMs as causal reasoners or assistants for causal analysis \cite{kiciman2023causal}.

Beyond such qualitative reasoning, recent work uses LLMs for \emph{quantitative} causal estimation: DoubleLingo employs LLM-based nuisance models for high-dimensional text confounding \cite{veljanovski2024doublelingo}; CALM calibrates potentially biased LLM potential-outcome predictions in randomized experiments \cite{ruan2025calm}; GATE imputes LLM counterfactual outcomes to augment a downstream CATE learner \cite{huynh2025gate}; and CURL injects uncertainty-selected LLM representations into CATE learners \cite{xu2026curl}. GATE and CURL are closest to us, yet both strengthen a generic CATE learner---through imputed outcomes or input features---and keep the LLM inside the training or inference pipeline. \method{} instead treats paired LLM profiles only as an auxiliary uplift \emph{prior}, debiases it with factual residuals from a doubly robust score, and distills it into an LLM-free pointwise ranker for large-scale serving. This is consistent with evidence that LLM-simulated interventions behave observationally rather than experimentally \cite{lin2026illusion}, motivating our correction of the prior with real treatment--outcome feedback rather than trust in the LLM as a causal oracle.

This positive role is especially natural in our setting. Advertiser attributes and behavioral trajectories encode recognizable business concepts---budget pressure, utilization, historical willingness, and recent performance trends---that an LLM can organize into a coherent profile and reason about under two explicitly contrasted incentive scenarios. The resulting paired outputs supply dense potential-response and uplift preferences for every training advertiser, the counterfactual
 structure that single-world factual labels cannot provide. This extends LLM-assisted behavioral reasoning to uplift learning under missing counterfactual labels.

\section{Problem Formulation}
\subsection{Observed Data and Potential Outcomes}
We observe $n$ advertiser records $\mathcal{D}=\{(x_i,t_i,y_i)\}_{i=1}^{n}$, where $x_i\in\mathcal{X}$ contains static attributes, recent behavior sequences, and recommendation context; $t_i\in\{0,1\}$ indicates whether the platform issues a pop-up reminder with a conditional rebate; and $y_i\in\{0,1\}$ indicates whether the advertiser adopts the budget-increase recommendation. Under the potential-outcome framework, $Y_i(1)$ and $Y_i(0)$ denote adoption with and without the incentive. We define
\begin{align}
\mu_t(x)&=\E[Y(t)\mid X=x],\quad t\in\{0,1\},\\
\tau(x)&=\mu_1(x)-\mu_0(x).
\end{align}
We call $\mu_1$ the \emph{post-incentive adoption probability} and $\tau$ the \emph{uplift effect}. Following the standard potential-outcome framework, identification assumes consistency, overlap $0<e(x)<1$ for $e(x)=P(T=1\mid X=x)$, and no unmeasured confounding $Y(t)\perp T\mid X$ \cite{rosenbaum1983propensity,rubin2005causal}.

\subsection{Advertiser Rebate Decision}
Let $V(x)$ be the estimated incremental advertising value conditional on adoption and $C(x)$ be the rebate paid after adoption. The expected gain of treatment relative to no treatment is
\begin{equation}
G(x)=\mu_1(x)(V(x)-C(x))-\mu_0(x)V(x)
=\tau(x)V(x)-\mu_1(x)C(x).
\label{eq:profit}
\end{equation}
Equation~\eqref{eq:profit} separates incremental value from response-dependent cost. A high post-incentive adoption probability alone may identify advertisers who would adopt without treatment; a high uplift effect identifies advertisers whose adoption is actually changed by the incentive. We therefore learn both $\mu_1$ and $\tau$. The learned 
$\hat\tau$ and $\hat\mu_1$ can be combined with estimated value and rebate cost to construct a cost-aware allocation score: $\hat\tau$ ranks incremental adoption, while calibrated $\hat\mu_1$ governs response-dependent rebate cost. Our
study validates the two quantities this rule consumes.

\subsection{Learning Objective}
For each advertiser, the model outputs a post-incentive response
estimate $\hat\mu_1(x)$ and an uplift estimate $\hat\tau(x)$.
We aim for $\hat\mu_1$ to provide calibrated post-incentive response
probabilities and $\hat\tau$ to accurately prioritize advertisers by
treatment effect. The corresponding evaluation metrics are described
in Section~\ref{section6.5}.

\section{Method}
\label{sec:method}
\subsection{Overview}
\begin{figure*}[ht]
    \centering
    \includegraphics[width=0.95\textwidth]{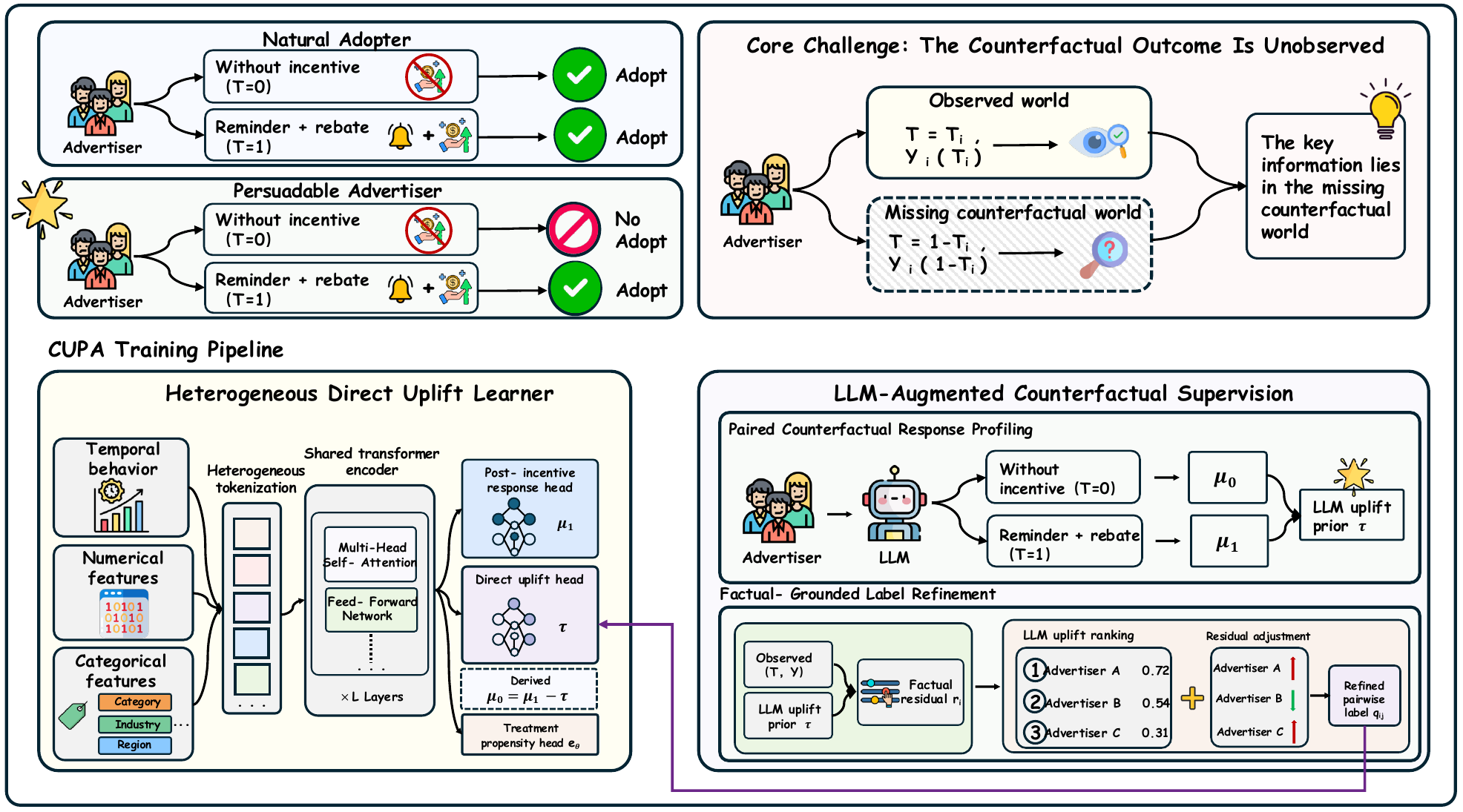}
    \caption{Overview of \method. A Transformer predicts post-incentive response and uplift, paired LLM profiles provide counterfactual supervision, and factual residuals refine the pairwise uplift labels.}
    \label{fig:overview}
\end{figure*}

Figure~\ref{fig:overview} summarizes \method. A heterogeneous Transformer encodes advertiser behavior and directly predicts the post-incentive adoption probability $\hat\mu_1$, the uplift effect $\hat\tau$, and the treatment propensity. An offline LLM evaluates the same advertiser under two hypothetical scenarios and provides a paired counterfactual response profile. The LLM profile and factual $(T,Y)$ feedback are then combined into a soft pairwise uplift label that supervises the uplift head. Only the pointwise Transformer is retained for online inference.

\subsection{Heterogeneous Advertiser Encoder}
Advertiser response depends jointly on recent dynamics, static attributes, and strategy context. Instead of concatenating all variables into a single vector, we tokenize three feature groups into a shared $d$-dimensional space.

\paragraph{Temporal tokens.} Seven behavior channels observed over seven days are transposed by time and projected with a linear layer, resulting in seven daily tokens with positional embeddings.

\paragraph{Numerical tokens.} Each of 67 scalar features is independently embedded as $x_k w_k+b_k\in\R^d$, following feature tokenization for tabular Transformers \cite{gorishniy2021fttransformer}.

\paragraph{Categorical tokens.} Each of 11 categorical fields is mapped through a field-specific embedding and linear projection. A learnable $[\mathrm{CLS}]$ token is prepended, yielding 86 tokens in total. A two-layer, four-head Transformer with $d=64$ produces the shared representation $h_i$ from the $[\mathrm{CLS}]$ output.

\subsection{Direct Post-Incentive Response--Uplift Decomposition}
Conventional two-head models estimate $\hat\mu_0$ and $\hat\mu_1$ independently and obtain uplift by subtraction. We instead expose the two quantities required by the advertiser rebate decision:
\begin{align}
\hat\mu_1(x)&=\sigmoid(f_1(h)),\\
\hat\tau(x)&=s\tanh(f_\tau(h)),\\
\hat\mu_0(x)&=\clip\!\left(\hat\mu_1(x)-\hat\tau(x),\epsilon,1-\epsilon\right),
\label{eq:direct_heads}
\end{align}
where $s$ controls the scale of the direct uplift prediction.
The clipping in Eq.~\eqref{eq:direct_heads} is used only as a
numerical safeguard to keep the derived response within the valid
probability range. Empirically, clipping is activated for only
$0.3\%$ of instances on the industrial test set, with a mean
consistency deviation
$\left|\hat\tau-(\hat\mu_1-\hat\mu_0)\right|$ of $0.0006$.
Thus, the direct uplift prediction and the implied difference between the two response surfaces coincide for nearly all instances. The post-incentive response head predicts the probability that an advertiser adopts after receiving the incentive, while the uplift head directly predicts the incremental adoption effect. The factual response loss is
\begin{equation}
\mathcal{L}_{\mathrm{factual}}=
\frac{1}{n}\sum_i T_i\ell_{\mathrm{BCE}}(Y_i,\hat\mu_1(X_i))
+(1-T_i)\ell_{\mathrm{BCE}}(Y_i,\hat\mu_0(X_i)).
\end{equation}
We retain the propensity head and targeted regularization from DragonNet \cite{shi2019dragonnet} to explicitly model treatment assignment during training. The cross-fitted propensity estimate used in the factual-grounded score below is estimated out of fold and is kept separate from the prediction head. Importantly, $\hat\tau$ is not merely a diagnostic subtraction: it is a dedicated prediction channel that receives direct pairwise supervision below.

\subsection{LLM-Augmented Counterfactual Uplift Supervision}
\subsubsection{Paired Counterfactual Response Profiling}
For each advertiser, we serialize selected behavior, attributes, and recommendation context into a natural-language profile. We construct two prompts that differ only in the intervention: no incentive ($T=0$) and incentive with a conditional advertising rebate ($T=1$). Prompt details are provided in Appendix~\ref{app:prompt}. The LLM returns
\begin{equation}
\widetilde{\mathbf r}_i^{\mathrm{LLM}}=
[\widetilde\mu_{0,i},\widetilde\mu_{1,i}],\qquad
\widetilde\tau_i=\widetilde\mu_{1,i}-\widetilde\mu_{0,i}.
\end{equation}
The paired profile supplies dense hypothetical responses for every advertiser. We use the post-incentive component to regularize the response head,
\begin{equation}
\mathcal{L}_{\mathrm{profile}}=
\frac{1}{n}\sum_i\ell_{\mathrm{BCE}}(\widetilde\mu_{1,i}, \hat\mu_1(X_i)),
\end{equation}
and convert the uplift profile into a soft preference between advertisers $i$ and $j$,
\begin{equation}
q_{ij}=\sigmoid\left(\frac{\widetilde\tau_i-\widetilde\tau_j}{\kappa}\right),
\label{eq:softpref}
\end{equation}
where $\kappa$ controls preference sharpness.

\subsubsection{Factual-Grounded Refinement with a Doubly Robust Score}
The paired LLM profile captures semantic response patterns, while logged treatment and adoption expose how such patterns manifest in the real system. We combine both signals through a doubly robust score \cite{kennedy2023dr, arno2026ranklearner}. Let $\hat e_i$ be a cross-fitted propensity estimate. We instantiate this score with the LLM-derived response profile as
\begin{equation}
\phi_i=\widetilde\tau_i+
\frac{T_i(Y_i-\widetilde\mu_{1,i})}{\hat e_i}
-\frac{(1-T_i)(Y_i-\widetilde\mu_{0,i})}{1-\hat e_i}.
\label{eq:drscore}
\end{equation}
The residual $r_i=\phi_i-\widetilde\tau_i$ expresses the factual information contributed beyond the semantic profile. For a pair $(i,j)$, $\Delta_{ij}=r_i-r_j$ gives the relative factual adjustment. Motivated by the one-step influence-function correction used in orthogonal treatment-effect ranking \cite{arno2026ranklearner}, we refine the LLM preference as
\begin{align}
\omega_{ij}&=\frac{1}{\kappa}q_{ij}(1-q_{ij}),\\
\widetilde q_{ij}&=\clip(q_{ij}+\omega_{ij}\Delta_{ij},\epsilon,1-\epsilon).
\label{eq:correctedpref}
\end{align}
Equation~(15) should be interpreted as a clipped one-step correction
to the LLM-induced soft preference. The double-robust guarantee
applies to the score $\phi_i$ in Eq.~(13), rather than directly to the
final pairwise label $\tilde q_{ij}$. The weight $\omega_{ij}$ is largest near $q_{ij}=0.5$, so factual information has the greatest effect on advertisers whose relative uplift is hardest to distinguish. The model predicts
\begin{equation}
p_{ij}
=
\sigmoid\left(
\frac{\hat\tau(X_i)-\hat\tau(X_j)}{\kappa}
\right).
\end{equation}
and minimizes
\begin{equation}
\mathcal{L}_{\mathrm{uplift}}=
\frac{1}{|\mathcal{P}|}\sum_{(i,j)\in\mathcal{P}}
\ell_{\mathrm{BCE}}(\widetilde q_{ij},p_{ij}),
\label{eq:groundloss}
\end{equation}
where $\mathcal{P}$ is a random subset of training pairs. Equations~\eqref{eq:softpref}--\eqref{eq:groundloss} form a single label-construction pipeline: LLM scenario reasoning provides counterfactual coverage, and factual feedback improves the treatment-effect order encoded by those labels.

\subsection{Overall Objective and Inference}
The full objective is
\begin{equation}
\mathcal{L}=\mathcal{L}_{\mathrm{factual}}
+\lambda_p\mathcal{L}_{\mathrm{profile}}
+\lambda_u\mathcal{L}_{\mathrm{uplift}}
+\lambda_e\mathcal{L}_{\mathrm{propensity}}
+\mathcal{L}_{\mathrm{targeted}}.
\label{eq:total}
\end{equation}
We warm up the factual and profile losses before linearly introducing
$\mathcal{L}_{\mathrm{uplift}}$. At inference, the LLM, nuisance
models, and pair construction are discarded. A single Transformer
forward pass directly produces the post-incentive response estimate
$\hat\mu_1$ and the uplift estimate $\hat\tau$ for pointwise serving.

\section{Analysis of Factual-Grounded Labels}
\label{sec:analysis}

This section explains why factual treatment--outcome information
provides a useful correction to the LLM counterfactual profile.

\begin{lemma}[Conditional unbiasedness of the doubly robust score]
Under consistency, overlap, and unconfoundedness, let
$\bar e(x)$ denote a candidate propensity function and let
$m_0(x)$ and $m_1(x)$ be arbitrary response functions. Define
\begin{equation}
\phi_m(W)
=
m_1(X)-m_0(X)
+
\frac{T(Y-m_1(X))}{\bar e(X)}
-
\frac{(1-T)(Y-m_0(X))}{1-\bar e(X)}.
\end{equation}
Then $\E[\phi_m(W)\mid X=x]=\tau(x)$ if either
\[
\bar e(x)=e(x),
\qquad\text{or}\qquad
\bigl(m_0(x),m_1(x)\bigr)
=
\bigl(\mu_0(x),\mu_1(x)\bigr).
\]
\end{lemma}

\begin{proof}
If $\bar e=e$, conditioning on $X=x$ gives
$\E[TY/e\mid X]=\mu_1(x)$ and
$\E[(1-T)Y/(1-e)\mid X]=\mu_0(x)$, and the terms involving
$m_0$ and $m_1$ cancel. If instead $m_t=\mu_t$ for
$t\in\{0,1\}$, the conditional residual terms have zero mean,
yielding the same result.
\end{proof}

With $m_t=\widetilde\mu_t$ and $\bar e=\hat e$, the LLM profile
provides the plug-in response surfaces, while the factual residual
terms incorporate observed treatment and adoption information.
Importantly, the LLM profile itself is not assumed to be a
consistent causal estimator. When the propensity model is correctly
specified, the conditional mean of $\phi$ still targets the true
uplift even if the LLM response profile is imperfect. Because
inverse-propensity terms can have high variance under weak overlap,
we use this signal to refine the LLM-induced pairwise preference
rather than regress $\phi$ directly.

\paragraph{Interpretation of the one-step refinement.}
Our pairwise correction follows the influence-function construction
of Rank-Learner~\cite{arno2026ranklearner}, but uses the
LLM-induced uplift as the initial semantic preference. To see its
effect, let
\[
d_{ij}=\tau(X_i)-\tau(X_j), \qquad
\widetilde d_{ij}=\widetilde\tau_i-\widetilde\tau_j,
\]
and $g(d)=\sigmoid(d/\kappa)$. When
$\E[\phi_i\mid X_i]=\tau(X_i)$,
\[
\E[\Delta_{ij}\mid X_i,X_j]
=
d_{ij}-\widetilde d_{ij}.
\]
Moreover,
\[
g'(\widetilde d_{ij})
=
\frac{1}{\kappa}q_{ij}(1-q_{ij})
=
\omega_{ij}.
\]
Therefore, before clipping,
\begin{equation}
\E[q_{ij}+\omega_{ij}\Delta_{ij}\mid X_i,X_j]
=
g(\widetilde d_{ij})
+
g'(\widetilde d_{ij})
(d_{ij}-\widetilde d_{ij}),
\end{equation}
which is the first-order expansion of the true soft preference $g(d_{ij})$ around the LLM-induced margin. Equivalently, before clipping, \begin{equation} \mathbb{E}[\tilde q_{ij}\mid X_i,X_j] = g(d_{ij}) + O\!\left((d_{ij}-\tilde d_{ij})^2\right). \end{equation} Hence, the refined label provides a local one-step approximation rather than an exactly doubly robust estimator of the true soft preference; the double-robust statement in Lemma~1 applies to $\phi_i$. The refinement is therefore most reliable when the LLM-induced uplift margin is locally informative.

The factor
$q_{ij}(1-q_{ij})/\kappa$
is largest for uncertain preferences around $q_{ij}=1/2$ and
decreases toward zero for confident pairs. Consequently, factual
feedback has the strongest influence where the LLM provides the
least decisive uplift ordering.

\section{Experimental Setup}
\label{sec:experiment}
\subsection{Industrial Dataset}
We evaluate \method{} on large-scale production logs from JD.com's advertising platform. Each instance corresponds to a budget-increase recommendation for an advertiser and contains the incentive indicator, binary adoption outcome, seven-day behavior sequences, static numerical and categorical attributes, and strategy context. The treatment is a pop-up reminder with a conditional rebate on subsequent advertising spend. Table~\ref{tab:data} summarizes the dataset.

\begin{table}[t]
\centering
\caption{Statistics of the industrial advertiser-incentive dataset.}
\label{tab:data}
\small
\begin{tabular}{lr}
\toprule
Statistic & Value \\
\midrule
Number of records & 1,074,601 \\
Number of pin & 57,369 \\
Adoption rate & 4.56\% \\
Treatment rate & 38.77\% \\
Behavior window & 7 days \\
Temporal / numerical / categorical fields & 7 / 67 / 11 \\
\bottomrule
\end{tabular}
\end{table}

The 1{,}074{,}601 records span 57369 unique advertisers,
and an advertiser may receive recommendations on different days.
Each budget-increase recommendation is valid only on the day it is
issued, and adoption is observed on the same day, while all features,
including the seven-day behavior window, are constructed strictly
before the recommendation. Because outcomes are same-day, the outcome
windows of an advertiser's repeated recommendations do not overlap. The dataset consists of historical production logs collected under
the platform's existing incentive policy. We use a 60/20/20 train/validation/test split; to guard
against leakage, we additionally consider an advertiser-disjoint split
(all records of an advertiser stay in one fold) and a temporal split
(test uses the most recent recommendations).

\subsection{Semi-Synthetic Benchmark}
We additionally evaluate on the standard IHDP-100 semi-synthetic benchmark \cite{hill2011bayesian,shalit2017cfr}, which contains 100 replications, each with 747 instances, 25 pre-treatment covariates, and simulated potential outcomes. We follow the released train/test split for each replication and report out-of-sample performance on the held-out test set, averaged over all 100 replications as mean $\pm$ standard deviation. All treatment-effect metrics are computed on the original outcome scale. 

To instantiate \method{} on IHDP, the predictive model uses the original covariates, while the LLM input is serialized into 19 semantically interpretable child and family fields derived from them [e.g., by collapsing the seven site indicators into one categorical field]. Only pre-treatment information is exposed to the LLM; treatment assignments, observed or counterfactual outcomes, and ground-truth treatment effects are excluded. We also omit the benchmark name from the prompt to reduce potential benchmark contamination. Since IHDP has a continuous outcome, we replace the sigmoid response outputs and BCE losses used for the industrial binary task with linear regression outputs and squared-error losses; the uplift head is correspondingly unbounded rather than using the industrial $s=0.1$ scaling. We retain the $\mu_1+\tau$ parameterization and pairwise counterfactual supervision.

\subsection{Baselines}
We compare \method{} against three groups of representative baselines.
(1) \textbf{Meta-learners} include S-Learner, T-Learner, X-Learner,
DR-Learner, and DML
\cite{kunzel2019metalearners,nie2021rlearner}, covering shared-response,
separate-response, imputation-based, and orthogonalized treatment-effect
estimation. Each method is evaluated with both random forest (RF) and
multilayer perceptron (MLP) base learners.
(2) \textbf{Specialized causal estimators} include Causal Forest and
LinearDML \cite{wager2018causalforest}, representing nonlinear
tree-based and residualized linear CATE estimation.
(3) \textbf{Deep uplift models} include CFRNet, DESCN, TSCAN, and
DragonNet
\cite{shalit2017cfr,zhong2022descn,shi2019dragonnet,zhang2026tscan},
which model treatment effects through balanced representations,
multi-task outcome modeling, pseudo-uplift supervision, or targeted
regularization. We additionally include Rank-Learner
\cite{arno2026ranklearner}, which directly optimizes treatment-effect
ordering using Neyman-orthogonal pairwise supervision.

\subsection{Implementation Details}
The Transformer has two layers, four attention heads, hidden size 64, and GELU activations. The uplift head uses $s=0.1$. We set $\lambda_p=0.3$, $\lambda_u=0.5$, and $\kappa=0.1$, with two warm-up epochs and a two-epoch linear ramp for the pairwise loss. Models are trained for at most 150 epochs with early stopping patience 20. The propensity model is estimated by five-fold out-of-fold random forests with 200 trees, maximum depth 6, and minimum leaf size 50. Paired profiles are generated offline with Qwen3-8B, which provides a favorable trade-off between counterfactual supervision quality and generation cost, as analyzed in Section~\ref{llm_scale}.

\subsection{Evaluation Metrics}
\label{section6.5}
\paragraph{Industrial uplift prioritization.} On the production dataset, where individual counterfactual outcomes are unobserved, we follow standard industrial uplift evaluation and report AUUC, Qini score, and uplift@top-10\%. All methods are evaluated on the same fixed held-out split, providing a common protocol for treatment-prioritization comparison. 

\paragraph{Semi-synthetic benchmark evaluation.} On IHDP, the semi-synthetic outcome construction provides ground-truth treatment effects. We therefore directly evaluate $\hat{\tau}$ using $\sqrt{\mathrm{PEHE}}$, Spearman correlation between predicted and true individual effects, and ATE error. The former measures treatment-effect estimation accuracy, whereas Spearman correlation directly evaluates effect-ranking agreement.

\paragraph{Post-incentive response.} On treated test samples, we evaluate
$\hat{\mu}_1$ using binary cross-entropy (BCE) and expected
calibration error (ECE) \cite{guo2017calibration}. These metrics
assess the probabilistic accuracy and calibration of the
post-incentive response estimate, which is directly relevant to
response-dependent rebate estimation.

\section{Results}
\label{sec:results}
\subsection{Main Results}

Table~\ref{tab:main} shows that \method{} consistently
outperforms all baselines on the three metrics.
Compared with the strongest baseline for each metric,  \method{} improves AUUC from 0.0627 (Causal Forest) to 0.1485 (+136.8\%), Qini from 0.2804 (Causal Forest) to 0.4375 (+56.0\%), and uplift@10\% from 0.1345 (DragonNet) to 0.2572 (+91.2\%).
The particularly strong improvement at the top of the ranking is
important for our setting, where incentives are allocated only to a
limited subset of advertisers.

We attribute this advantage to the additional supervision provided
directly for uplift learning. Existing methods must recover
heterogeneous treatment effects primarily from sparse factual
treatment--outcome observations, while the effect of the unobserved
counterfactual remains weakly constrained. In contrast, \method{}
explicitly parameterizes the uplift effect and augments its training
with paired LLM counterfactual profiles, providing dense relative
uplift information for every advertiser. More importantly, the LLM
signal is not used as a standalone pseudo-label: factual
treatment--adoption residuals further refine the induced pairwise
preferences, grounding the semantic counterfactual prior in observed
business feedback. The consistent gains in both overall AUUC and
uplift@10\% suggest that this combination enables \method{} to better
distinguish advertisers whose adoption is genuinely changed by the
incentive from those with merely high natural response.

These gains are not an artifact of the splitting protocol: under the
advertiser-disjoint and temporal splits, \method{} attains AUUC of 0.1472 and 0.1456, both comparable to the multi-seed variation of the main split ($0.1485\pm0.0048$), indicating that the improvements are not
driven by advertiser-identity memorization or temporal leakage.

\begin{table*}[ht]
\centering
\caption{Performance on the 1.07M industrial advertiser-incentive dataset under the fixed test split. Higher is better.}
\label{tab:main}
\small
\setlength{\tabcolsep}{4.1pt}
\begin{tabular}{llrrr}
\toprule
Family & Method & AUUC & Qini & Uplift@10\% \\
\midrule

\multirow{10}{*}{Meta-learners}
& S-Learner (RF)   & $0.0000 \pm 0.0000$ & $0.0001 \pm 0.0002$ & $-0.0078 \pm 0.0021$ \\
& S-Learner (MLP)  & $0.0028 \pm 0.0009$ & $0.0147 \pm 0.0043$ & $-0.0057 \pm 0.0046$ \\
& T-Learner (RF)   & $0.0007 \pm 0.0001$ & $0.0044 \pm 0.0008$ & $-0.0009 \pm 0.0032$ \\
& T-Learner (MLP)  & $0.0084 \pm 0.0014$ & $0.0466 \pm 0.0075$ & $0.0006 \pm 0.0051$ \\
& X-Learner (RF)   & $0.0000 \pm 0.0001$ & $0.0002 \pm 0.0009$ & $-0.0040 \pm 0.0031$ \\
& X-Learner (MLP)  & $0.0040 \pm 0.0011$ & $0.0214 \pm 0.0067$ & $-0.0067 \pm 0.0055$ \\
& DR-Learner (RF)  & $0.0447 \pm 0.0019$ & $0.2171 \pm 0.0062$ & $0.0451 \pm 0.0048$ \\
& DR-Learner (MLP) & $0.0373 \pm 0.0064$ & $0.1911 \pm 0.0288$ & $0.1112 \pm 0.0087$ \\
& DML (RF)         & $0.0488 \pm 0.0030$ & $0.2291 \pm 0.0088$ & $0.0564 \pm 0.0062$ \\
& DML (MLP)        & $0.0378 \pm 0.0059$ & $0.1930 \pm 0.0263$ & $0.1110 \pm 0.0171$ \\
\midrule

\multirow{2}{*}{Specialized causal estimators}
& Causal Forest    & $\mathbf{0.0627} \pm 0.0022$ & $\mathbf{0.2804} \pm 0.0065$ & $0.1002 \pm 0.0193$ \\
& LinearDML        & $0.0317 \pm 0.0014$ & $0.1541 \pm 0.0078$ & $0.0882 \pm 0.0089$ \\
\midrule

\multirow{5}{*}{Deep uplift models}
& CFR-Net   & $0.0498 \pm 0.0107$ & $0.2385 \pm 0.0323$ & $0.0951 \pm 0.0268$ \\
& DESCN     & $0.0372 \pm 0.0196$ & $0.1910 \pm 0.0809$ & $0.0862 \pm 0.0433$  \\
& TSCAN     & $0.0340 \pm 0.0322$ & $0.1588 \pm 0.1130$ & $0.0464 \pm 0.0701$ \\
& DragonNet & $0.0576 \pm 0.0093$ & $0.2650 \pm 0.0325$ & $\mathbf{0.1345} \pm 0.0248$  \\
& Rank-Learner & $0.0427 \pm 0.0088$ & $0.1957 \pm 0.0337$ & $0.1344 \pm 0.0068$ \\
\midrule

\rowcolor{MyRowColor}
\multirow{-1}{*}{Ours}
& \textbf{\method{}}
& $\mathbf{0.1485 \pm 0.0048}$ & $\mathbf{0.4375 \pm 0.0110}$ &  $\mathbf{0.2572 \pm 0.0151}$ \\

\bottomrule
\end{tabular}
\end{table*}

\subsection{Treatment-Effect Estimation and Ranking on IHDP}
\label{sec:ihdp}

We further evaluate \method{} on 100 replications of the IHDP
semi-synthetic benchmark, where simulated potential outcomes provide
known treatment effects for direct evaluation. This setting complements
the industrial experiment by allowing both treatment-effect magnitude
and ordering to be compared directly with their ground-truth
counterparts. Table~\ref{tab:ihdp} reports
$\sqrt{\mathrm{PEHE}}$ for individual effect estimation,
Spearman correlation for effect ranking, and ATE error for
population-level effect estimation.

\begin{table}[t]
\centering
\caption{Treatment-effect estimation and ranking on IHDP over
100 replications (mean $\pm$ std).}
\label{tab:ihdp}
\small
\setlength{\tabcolsep}{3.8pt}
\begin{tabular}{lccc}
\toprule
Method &
$\sqrt{\mathrm{PEHE}}\downarrow$ &
Spearman $\uparrow$ &
ATE Err. $\downarrow$ \\
\midrule
S-Learner (RF)   & $0.592\pm0.025$ & $0.617\pm0.041$ & $0.061\pm0.015$ \\
S-Learner (MLP)  & $0.784\pm0.181$ & $0.367\pm0.209$ & $0.158\pm0.055$ \\
T-Learner (RF)   & $0.586\pm0.027$ & $0.623\pm0.051$ & $0.062\pm0.010$ \\
T-Learner (MLP)  & $1.049\pm0.268$ & $0.672\pm0.075$ & $0.425\pm0.465$ \\
X-Learner (RF)   & $0.507\pm0.066$ & $0.628\pm0.027$ & $\mathbf{0.033\pm0.018}$ \\
X-Learner (MLP)  & $0.995\pm0.240$ & $0.375\pm0.204$ & $0.307\pm0.300$ \\
DR-Learner (RF)  & $1.294\pm0.221$ & $0.492\pm0.116$ & $0.061\pm0.048$ \\
DR-Learner (MLP) & $1.128\pm0.197$ & $0.336\pm0.309$ & $0.448\pm0.181$ \\
DML (RF)  & $3.245\pm0.664$ & $0.310\pm0.118$ & $0.313\pm0.205$ \\
DML (MLP) & $5.811\pm1.168$ & $0.300\pm0.111$ & $1.346\pm0.765$ \\
LinearDML         & $0.748\pm0.093$ & $0.808\pm0.040$ & $0.062\pm0.047$ \\
Causal Forest     & $0.540\pm0.126$ & $0.802\pm0.024$ & $0.085\pm0.075$ \\
CFRNet            & $0.722\pm0.052$ & $0.617\pm0.052$ & $0.108\pm0.075$ \\
DragonNet         & $0.685\pm0.097$ & $0.646\pm0.010$ & $0.134\pm0.016$ \\
DESCN             & $0.678\pm0.201$ & $0.807\pm0.064$ & $0.284\pm0.263$ \\
TSCAN             & $0.677\pm0.081$ & $0.725\pm0.037$ & $0.113\pm0.062$ \\
\midrule
\rowcolor{MyRowColor}
\textbf{\method{}} &
$\mathbf{0.446\pm0.107}$ &
$\mathbf{0.827\pm0.065}$ &
$0.063\pm0.061$ \\
\bottomrule
\end{tabular}
\end{table}
\method{} achieves the best individual treatment-effect estimation
and ranking performance among the compared methods. It obtains a
$\sqrt{\mathrm{PEHE}}$ of $0.446$, improving over the strongest
baseline, X-Learner (RF) at $0.507$, by approximately $12.0\%$.
\method{} also achieves the highest Spearman correlation of $0.827$,
outperforming strong ranking baselines including LinearDML ($0.808$),
DESCN ($0.807$), and Causal Forest ($0.802$). Its ATE error of
$0.063$ remains competitive, although X-Learner (RF) achieves the
lowest error for the population-average treatment effect.

The additional deep uplift baselines show a similar pattern. DESCN
achieves competitive ranking performance with a Spearman correlation
of $0.807$, but exhibits substantially larger errors in both individual
and population-level treatment-effect estimation. TSCAN improves over
DragonNet in effect ranking but remains behind \method{} in both
$\sqrt{\mathrm{PEHE}}$ and Spearman correlation. These results indicate
that the advantage of \method{} is not limited to comparisons with
classical causal estimators, but also holds against specialized deep
uplift architectures.

These results complement the industrial evaluation. In the
production logs, individual treatment effects are unobserved and
models are evaluated using population-level uplift prioritization
metrics. IHDP instead provides known treatment effects, enabling
direct evaluation of both effect magnitude and ordering across
multiple simulated outcome realizations. The consistent advantage of
\method{} under this complementary protocol provides additional
evidence that its gains reflect improved heterogeneous
treatment-effect learning rather than characteristics specific to the
industrial evaluation setting.

\subsection{Ablation of Direct and Counterfactual Supervision}

Table~\ref{tab:ablation} isolates the contributions of heterogeneous
feature modeling, counterfactual supervision, direct uplift
parameterization, and factual-grounded refinement. Replacing DragonNet
with the Dual-Response Transformer improves AUUC from 0.0576 to
0.0908 and Qini from 0.2650 to 0.3388, confirming the benefit of the
Transformer backbone. A matched Rank-Learner further improves
AUUC to 0.1060 and Qini to 0.3608, showing that orthogonal pairwise
ranking itself is effective, but remains substantially below the full
\method{}.

Introducing LLM counterfactual profiles with the conventional
dual-response parameterization achieves an AUUC of 0.1080 and a Qini
of 0.3869, slightly outperforming Rank-Learner and indicating
that the LLM profiles provide useful counterfactual information beyond statistical orthogonal ranking based on cross-fitted RF nuisance estimates. Replacing indirect response
differencing with a direct uplift head further raises AUUC to 0.1382
and Qini to 0.4207. This controlled comparison demonstrates that an
explicit $\tau$ head provides a more effective interface for exploiting
counterfactual ranking supervision.

Finally, Factual-Grounded Refinement improves AUUC from 0.1382 to
0.1485 and Qini from 0.4207 to 0.4375, while reducing $\mu_1$ ECE
from 0.0086 to 0.0046. Overall, \method{} improves AUUC by 63.5\%
over the Dual-Response Transformer and by 40.1\% over the matched
Rank-Learner, showing that its gains arise from the combination
of LLM counterfactual supervision, direct uplift modeling, and factual
orthogonal refinement rather than from the ranking objective alone.

\begin{table*}[ht]
\centering
\caption{Ablation of LLM counterfactual supervision, direct uplift
modeling, and factual-grounded refinement, together with a matched
Rank-Learner baseline using the same Transformer backbone.
Higher AUUC and Qini and lower $\mu_1$ ECE are better.}
\label{tab:ablation}
\small

\begin{tabular}{lccccrrr}
\toprule
Configuration
& Explicit $\tau$
& LLM profile
& Pairwise label
& Orth. DR
& AUUC
& Qini
& $\mu_1$ ECE \\
\midrule

DragonNet
& -- & -- & -- & --
& 0.0576 & 0.2650 & 0.0070 \\

Dual-Response Transformer
& -- & -- & -- & --
& 0.0908 & 0.3388 & 0.0150 \\

Rank-Learner + Transformer
& -- & -- & \checkmark & \checkmark
& 0.1060 & 0.3608 & 0.0065 \\

\midrule

$+\;$LLM Counterfactual Supervision
& -- & \checkmark & \checkmark & --
& 0.1080 & 0.3869 & 0.0093 \\

$+\;$Direct Uplift Modeling
& \checkmark & \checkmark & \checkmark & --
& 0.1382 & 0.4207 & 0.0086 \\

\rowcolor{MyRowColor}
$+\;$Factual-Grounded Refinement (\method)
& \checkmark & \checkmark & \checkmark & \checkmark
& \textbf{0.1485} & \textbf{0.4375} & \textbf{0.0046} \\

\bottomrule
\end{tabular}
\end{table*}

\subsection{Are LLM Counterfactual Profiles Informative?}

\begin{figure}[ht]
    \centering \includegraphics[width=0.50\textwidth]{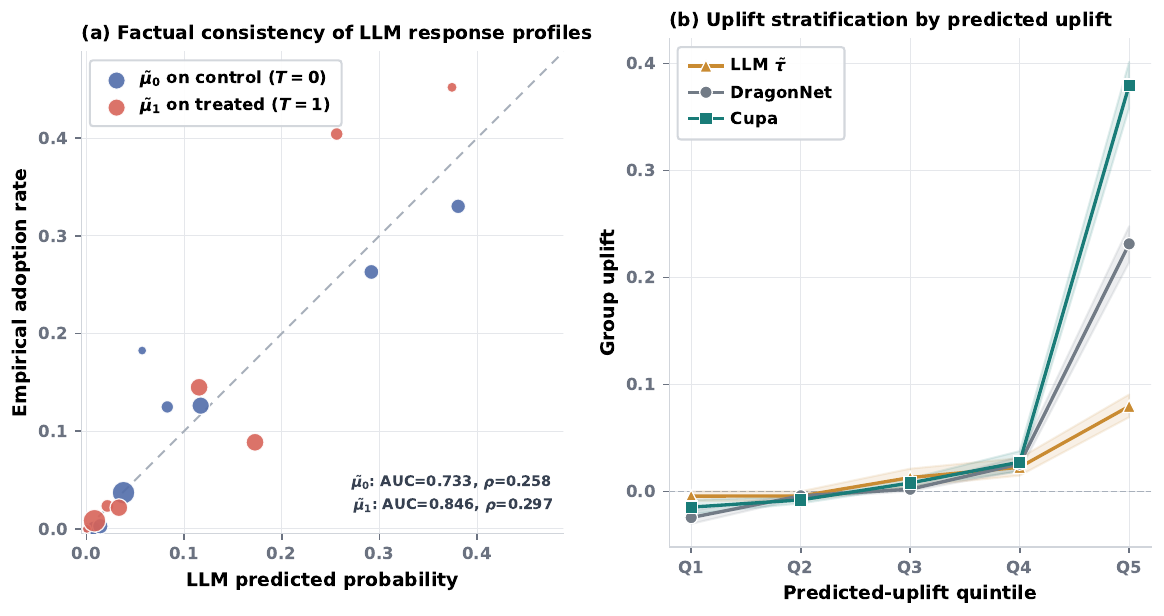}
\caption{Informativeness of the LLM counterfactual profiles.
(a) Factual consistency of the paired LLM response profile. We evaluate
the no-incentive response score $\tilde{\mu}_0$ on control advertisers
and the incentive response score $\tilde{\mu}_1$ on treated advertisers.
The dashed diagonal denotes $y=x$.
(b) Uplift stratification by predicted uplift. For each method, test
advertisers are independently ranked by its predicted uplift and
partitioned into five equal-sized groups from Q1 (lowest) to Q5
(highest). The vertical axis reports  the observed group uplift with 95\% confidence intervals. The LLM-induced uplift prior
$\tilde{\tau}$ provides meaningful treatment-effect stratification,
while \method{} yields substantially stronger separation of high-uplift
advertisers.}
\label{fig4}
\end{figure}

To examine whether the LLM-generated counterfactual profiles provide
informative supervision for uplift learning, we evaluate them from two
complementary perspectives. First, we assess whether the two response
scores $\tilde{\mu}_0$ and $\tilde{\mu}_1$ are consistent with observed
advertiser responses on their corresponding factual populations.
Second, we examine whether the induced uplift prior
$\tilde{\tau}=\tilde{\mu}_1-\tilde{\mu}_0$ can distinguish advertisers
with different treatment responsiveness. The results are shown in
Figure~\ref{fig4}.

Figure~\ref{fig4}(a) shows clear factual consistency of the LLM response
profiles. The no-incentive response score $\tilde{\mu}_0$ achieves an
AUC of 0.733 on control advertisers, while the incentive response score
$\tilde{\mu}_1$ achieves an AUC of 0.846 on treated advertisers.
Moreover, both scores are positively correlated with empirical adoption
rates, with Spearman correlations of $0.258$ and $0.297$, respectively.
Across prediction bins, higher LLM response scores generally correspond
to higher observed adoption rates. These results indicate that the LLM
profiles capture meaningful advertiser response patterns under both
treatment scenarios.

Figure~\ref{fig4}(b) further shows that this information extends to
uplift ordering. When advertisers are grouped according to the
LLM-induced uplift prior $\tilde{\tau}$, the  observed group uplift increases from the lower-score to the higher-score
quintiles, with the highest-ranked group exhibiting substantially larger
uplift. This demonstrates that paired LLM scenario reasoning provides
useful information for identifying advertisers with stronger observed treatment
responsiveness. In comparison, \method{} produces a substantially larger
separation between low- and high-uplift groups, especially at the top of
the ranking, showing that the model can further strengthen the
counterfactual signal provided by the LLM profiles. Together with the
improvement from LLM Counterfactual Supervision in
Table~\ref{tab:ablation}, these results confirm that the paired LLM
profiles provide effective auxiliary supervision for uplift learning.

\subsection{Post-Incentive Response Quality}

Table~\ref{tab:response} evaluates the post-incentive response
estimate $\mu_1$ on treated test samples. \method{} achieves the best
performance on all metrics, with an ECE of
0.0046 and a BCE of 0.0771. Compared with the strongest conventional
baselines, these results show that the improved uplift ranking of
\method{} does not come at the expense of post-incentive response
estimation; instead, it also provides more accurate and better calibrated estimates of $\mu_1$, which is important because $\mu_1$
directly determines the expected rebate cost.

\begin{table}[ht] \centering \caption{Post-incentive response quality on treated test samples. Lower BCE and ECE are better.} \label{tab:response} \small \begin{tabular}{lrr} \toprule Method & $\mu_1$ ECE $\downarrow$ & $\mu_1$ BCE $\downarrow$ \\ \midrule CFRNet & 0.0110 & 0.0989 \\ DESCN & 0.0075 & 0.1112 \\ TSCAN & 0.0068 & 0.0946 \\ DragonNet & 0.0070 & 0.0995 \\ Dual-Response Transformer & 0.0150 & 0.0974 \\ Direct-Uplift Transformer & 0.0058 & 0.0853 \\ $+\;$LLM Counterfactual Supervision & 0.0086 & 0.0825 \\ \rowcolor{MyRowColor} \method & \textbf{0.0046} & \textbf{0.0771} \\ \bottomrule \end{tabular} \end{table}

\subsection{Sensitivity to LLM Scale for Counterfactual Supervision}
\label{llm_scale}
Table~\ref{tab:llm_scale} examines the effect of LLM scale on
counterfactual supervision while keeping the \method{} architecture
and training protocol fixed. Scaling from 0.6B to 8B substantially
improves AUUC from 0.0856 to 0.1485 and Qini from 0.3067 to 0.4375,
while reducing $\mu_1$ ECE from 0.0138 to 0.0046. Beyond 8B, the
gains diminish: 32B yields only a modest AUUC improvement despite
roughly three times the generation cost, and 235B achieves the best
AUUC of 0.1669 at about six times the cost of 8B. Overall, stronger
LLMs provide higher-quality counterfactual supervision but with clear
diminishing returns, making Qwen3-8B a practical cost--performance
trade-off in our setting.

\begin{table}[ht]
\centering
\caption{Effect of LLM scale on counterfactual supervision. All
configurations use the same \method{} architecture and training
protocol, differing only in the LLM used to generate paired
counterfactual profiles. Generation cost is measured in GPU-hours
per one million paired profiles on NVIDIA H100 GPUs. Higher AUUC
and Qini and lower ECE and generation cost are better.}
\label{tab:llm_scale}
\small
\begin{tabular}{lrrrr}
\toprule
LLM
& AUUC $\uparrow$
& Qini $\uparrow$
& $\mu_1$ ECE $\downarrow$
& GPU-h / 1M $\downarrow$ \\
\midrule
Qwen3-0.6B  & 0.0856 & 0.3067 & 0.0138 & $\sim$16 \\
Qwen3-4B    & 0.1387 & 0.3626 & 0.0095 & $\sim$24 \\
Qwen3-8B    & 0.1485 & 0.4375 & 0.0046 & $\sim$40 \\
Qwen3-32B   & 0.1586 & 0.4267 & 0.0043 & $\sim$120 \\
Qwen3-235B  & 0.1669 & 0.4607 & 0.0028
             & $\sim$240 \\
\bottomrule
\end{tabular}
\end{table}

\section{Conclusion}
We introduced \method{} for advertiser-side rebate allocation, a less explored uplift setting in which the platform incentivizes businesses to adopt advertising budget recommendations. \method{} directly predicts post-incentive adoption and uplift through a $\mu_1+\tau$ decomposition. Paired LLM scenario reasoning then supplies counterfactual response profiles, and factual treatment--adoption information is used to refine the induced pairwise preferences through residuals from a cross-fitted doubly robust score. The resulting model combines semantic counterfactual coverage with real business feedback while retaining pointwise, LLM-free online inference. 
Experiments on more than one million production records demonstrate strong gains in uplift ranking and improved $\mu_1$ calibration, i.e., the value and cost quantities consumed by the cost-aware allocation
score. Future work will extend the present binary incentive setting to multiple rebate levels and to end-to-end budget-constrained allocation with realized value and rebate cost.

\appendix
\section{Additional Details}
\subsection{Counterfactual Prompt Template}
\label{app:prompt}

The LLM is instructed to act as an advertising-strategy expert and
estimate the advertiser's probability of adopting the current budget
recommendation within 24 hours. The input profile contains only
pre-treatment information, including:
(i) static advertiser attributes and lifecycle information;
(ii) recent historical adoption statistics;
(iii) seven-day budget, spend, exposure, click, and bidding trajectories;
(iv) current budget utilization and adjustment history; and
(v) the current system budget recommendation.
Treatment assignment and observed adoption outcomes are never included.

\paragraph{Scenario prompts.}
Given the shared profile above, we append one of the following
counterfactual conditions:

\begin{quote}
\small
\textbf{$T=0$ (without incentive):}
Assume that the advertiser does not receive the intervention associated
with this recommendation. Based only on the advertiser profile and
historical behavior, estimate the probability that the advertiser would
adopt the budget recommendation within 24 hours.

\medskip
\textbf{$T=1$ (with incentive):}
Assume that the advertiser receives the intervention associated with
this recommendation. Based only on the same advertiser profile and
historical behavior, estimate the probability that the advertiser would
adopt the budget recommendation within 24 hours.
\end{quote}

For both scenarios, the model is required to return the same structured
JSON output:
\begin{quote}
\small
\texttt{\{"adopt\_probability": <0--100>,}\\
\texttt{ "expected\_adjust": "<predicted adjustment>",}\\
\texttt{ "reasoning": "<brief evidence-based rationale>"\}}
\end{quote}

We convert \texttt{adopt\_probability} to a probability in $[0,1]$ and
denote the outputs from the two scenarios as
$\tilde{\mu}_0$ and $\tilde{\mu}_1$, respectively. Their difference
$\tilde{\tau}=\tilde{\mu}_1-\tilde{\mu}_0$ is used as the LLM-induced
uplift prior.

\section*{Ethical Considerations}

Our study uses advertiser-level behavioral and operational records from
an industrial advertising platform. Such data may contain commercially
sensitive information and therefore require appropriate data governance
and access control; we report only aggregated dataset statistics and
model-level experimental results and do not release raw industrial
records. Beyond data handling, the paired counterfactual profiles are
generated by an LLM and may reflect model biases that systematically
mis-rank certain advertiser segments; we therefore use the LLM only as
offline auxiliary supervision, never as the sole basis for an incentive
decision. Finally, because misallocated incentives can affect
advertisers' budgets and business outcomes, deployment should include
budget caps, aggregate monitoring for disparate impact across advertiser groups, and the ability to audit and roll back the allocation policy.

\bibliographystyle{ACM-Reference-Format}
\bibliography{wsdm2027}

@article{rubin2005causal,
  author = {Rubin, Donald B.},
  title = {Causal Inference Using Potential Outcomes: Design, Modeling, Decisions},
  journal = {Journal of the American Statistical Association},
  volume = {100},
  number = {469},
  pages = {322--331},
  year = {2005}
}

@article{rosenbaum1983propensity,
  author = {Rosenbaum, Paul R. and Rubin, Donald B.},
  title = {The Central Role of the Propensity Score in Observational Studies for Causal Effects},
  journal = {Biometrika},
  volume = {70},
  number = {1},
  pages = {41--55},
  year = {1983}
}

@article{kunzel2019metalearners,
  author = {K{\"u}nzel, S{\"o}ren R. and Sekhon, Jasjeet S. and Bickel, Peter J. and Yu, Bin},
  title = {Metalearners for Estimating Heterogeneous Treatment Effects Using Machine Learning},
  journal = {Proceedings of the National Academy of Sciences},
  volume = {116},
  number = {10},
  pages = {4156--4165},
  year = {2019}
}

@article{nie2021rlearner,
  author = {Nie, Xinkun and Wager, Stefan},
  title = {Quasi-Oracle Estimation of Heterogeneous Treatment Effects},
  journal = {Biometrika},
  volume = {108},
  number = {2},
  pages = {299--319},
  year = {2021}
}

@article{kennedy2023dr,
  author = {Kennedy, Edward H.},
  title = {Towards Optimal Doubly Robust Estimation of Heterogeneous Causal Effects},
  journal = {Electronic Journal of Statistics},
  volume = {17},
  number = {2},
  pages = {3008--3049},
  year = {2023}
}

@article{wager2018causalforest,
  author = {Wager, Stefan and Athey, Susan},
  title = {Estimation and Inference of Heterogeneous Treatment Effects Using Random Forests},
  journal = {Journal of the American Statistical Association},
  volume = {113},
  number = {523},
  pages = {1228--1242},
  year = {2018}
}

@inproceedings{shalit2017cfr,
  author = {Shalit, Uri and Johansson, Fredrik D. and Sontag, David},
  title = {Estimating Individual Treatment Effect: Generalization Bounds and Algorithms},
  booktitle = {Proceedings of the 34th International Conference on Machine Learning},
  pages = {3076--3085},
  year = {2017}
}

@inproceedings{shi2019dragonnet,
  author = {Shi, Claudia and Blei, David M. and Veitch, Victor},
  title = {Adapting Neural Networks for the Estimation of Treatment Effects},
  booktitle = {Advances in Neural Information Processing Systems},
  volume = {32},
  year = {2019}
}

@inproceedings{gorishniy2021fttransformer,
  author = {Gorishniy, Yury and Rubachev, Ivan and Khrulkov, Valentin and Babenko, Artem},
  title = {Revisiting Deep Learning Models for Tabular Data},
  booktitle = {Advances in Neural Information Processing Systems},
  volume = {34},
  pages = {18932--18943},
  year = {2021}
}

@article{arno2026ranklearner,
  author = {Arno, Henri and Frauen, Dennis and Javurek, Emil and Demeester, Thomas and Feuerriegel, Stefan},
  title = {Rank-Learner: Orthogonal Ranking of Treatment Effects},
  journal = {Proceedings of the 43rd International Conference on Machine Learning},
  volume = {306},
  year = {2026}
}

@inproceedings{kamran2024ranking,
  author = {Kamran, Faisal and Makar, Maggie and Wiens, Jenna},
  title = {Learning to Rank for Optimal Treatment Allocation under Resource Constraints},
  booktitle = {Proceedings of the 27th International Conference on Artificial Intelligence and Statistics},
  year = {2024}
}

@article{vanderschueren2024metalearners,
  author = {Vanderschueren, Toon and Verbeke, Wouter and Moraes, Felipe and Proen{\c{c}}a, Hugo Manuel},
  title = {Metalearners for Ranking Treatment Effects},
  journal = {arXiv preprint},
  year = {2024}
}

@inproceedings{goldenberg2020freelunch,
  author = {Goldenberg, Dmitri and Albert, Javier and Bernardi, Lucas and Estevez, Pablo},
  title = {Free Lunch! Retrospective Uplift Modeling for Dynamic Promotions Recommendation within ROI Constraints},
  booktitle = {Proceedings of the 14th ACM Conference on Recommender Systems},
  pages = {486--491},
  year = {2020},
  doi = {10.1145/3383313.3412215}
}

@inproceedings{albert2022promotions,
  author = {Albert, Javier and Goldenberg, Dmitri},
  title = {E-Commerce Promotions Personalization via Online Multiple-Choice Knapsack with Uplift Modeling},
  booktitle = {Proceedings of the 31st ACM International Conference on Information and Knowledge Management},
  year = {2022},
  doi = {10.1145/3511808.3557100}
}

@article{proenca2023ipc,
  author = {Proen{\c{c}}a, Hugo Manuel and Moraes, Felipe},
  title = {Incremental Profit per Conversion: A Response Transformation for Uplift Modeling in E-Commerce Promotions},
  journal = {arXiv preprint arXiv:2306.13759},
  year = {2023}
}

@inproceedings{sun2024e3ir,
  author = {Sun, Zexu and Yang, Hao and Liu, Dugang and Weng, Yunpeng and Tang, Xing and He, Xiuqiang},
  title = {End-to-End Cost-Effective Incentive Recommendation under Budget Constraint with Uplift Modeling},
  booktitle = {Proceedings of the 18th ACM Conference on Recommender Systems},
  pages = {560--569},
  year = {2024},
  doi = {10.1145/3640457.3688147}
}

@inproceedings{he2024rerum,
  author = {He, Bowei and Weng, Yunpeng and Tang, Xing and Cui, Ziqiang and Sun, Zexu and Chen, Liang and He, Xiuqiang and Ma, Chen},
  title = {Rankability-Enhanced Revenue Uplift Modeling Framework for Online Marketing},
  booktitle = {Proceedings of the 30th ACM SIGKDD Conference on Knowledge Discovery and Data Mining},
  year = {2024}
}

@inproceedings{wei2022cot,
  author = {Wei, Jason and Wang, Xuezhi and Schuurmans, Dale and Bosma, Maarten and Xia, Fei and Chi, Ed and Le, Quoc V. and Zhou, Denny},
  title = {Chain-of-Thought Prompting Elicits Reasoning in Large Language Models},
  booktitle = {Advances in Neural Information Processing Systems},
  volume = {35},
  year = {2022}
}

@inproceedings{kojima2022zeroshot,
  author = {Kojima, Takeshi and Gu, Shixiang Shane and Reid, Machel and Matsuo, Yutaka and Iwasawa, Yusuke},
  title = {Large Language Models are Zero-Shot Reasoners},
  booktitle = {Advances in Neural Information Processing Systems},
  volume = {35},
  year = {2022}
}

@article{kiciman2023causal,
  author = {K{\i}c{\i}man, Emre and Ness, Robert and Sharma, Amit and Tan, Chenhao},
  title = {Causal Reasoning and Large Language Models: Opening a New Frontier for Causality},
  journal = {arXiv preprint arXiv:2305.00050},
  year = {2023}
}

@inproceedings{guo2017calibration,
  author = {Guo, Chuan and Pleiss, Geoff and Sun, Yu and Weinberger, Kilian Q.},
  title = {On Calibration of Modern Neural Networks},
  booktitle = {Proceedings of the 34th International Conference on Machine Learning},
  pages = {1321--1330},
  year = {2017}
}

@inproceedings{liu2023efin,
  author = {Liu, Dugang and Tang, Xing and Gao, Han and Lyu, Fuyuan and He, Xiuqiang},
  title = {Explicit Feature Interaction-aware Uplift Network for Online Marketing},
  booktitle = {Proceedings of the 29th ACM SIGKDD Conference on Knowledge Discovery and Data Mining},
  pages = {4507--4515},
  year = {2023},
  doi = {10.1145/3580305.3599820}
}

@article{huang2024ecup,
  author = {Huang, Yinqiu and Wang, Shuli and Gao, Min and Wei, Xue and Li, Changhao and Luo, Chuan and Zhu, Yinhua and Xiao, Xiong and Luo, Yi},
  title = {Entire Chain Uplift Modeling with Context-Enhanced Learning for Intelligent Marketing},
  journal = {arXiv preprint arXiv:2402.03379},
  year = {2024}
}

@inproceedings{sun2025umlc,
  author = {Sun, Zexu and Han, Qiyu and Zhu, Minqin and Gong, Hao and Liu, Dugang and Ma, Chen},
  title = {Robust Uplift Modeling with Large-Scale Contexts for Real-time Marketing},
  booktitle = {Proceedings of the 31st ACM SIGKDD Conference on Knowledge Discovery and Data Mining},
  year = {2025},
  doi = {10.1145/3690624.3709293}
}

@article{zhang2026tscan,
  author = {Zhang, Hangtao and Li, Zhe and Zhang, Kairui},
  title = {TSCAN: Context-Aware Uplift Modeling via Two-Stage Training for Online Merchant Business Diagnosis},
  journal = {ACM Transactions on Knowledge Discovery from Data},
  year = {2026},
  doi = {10.1145/3806647}
}

@inproceedings{zheng2025promind,
  author = {Zheng, Xinzhe and Ji, Sijie and Sun, Jiawei and Chen, Renqi and Gao, Wei and Srivastava, Mani},
  title = {ProMind-LLM: Proactive Mental Health Care via Causal Reasoning with Sensor Data},
  booktitle = {Findings of the Association for Computational Linguistics: ACL 2025},
  pages = {20150--20171},
  year = {2025},
  doi = {10.18653/v1/2025.findings-acl.1033}
}

@article{hill2011bayesian,
  title={Bayesian Nonparametric Modeling for Causal Inference},
  author={Hill, Jennifer L.},
  journal={Journal of Computational and Graphical Statistics},
  volume={20},
  number={1},
  pages={217--240},
  year={2011},
  publisher={Taylor \& Francis},
  doi={10.1198/jcgs.2010.08162}
}

@inproceedings{zhong2022descn,
  title={DESCN: Deep Entire Space Cross Networks for Individual Treatment Effect Estimation},
  author={Zhong, Kailiang and Xiao, Fengtong and Ren, Yan and Liang, Yaorong and Yao, Wenqing and Yang, Xiaofeng and Cen, Ling},
  booktitle={Proceedings of the 28th ACM SIGKDD Conference on Knowledge Discovery and Data Mining},
  pages={4612--4620},
  year={2022},
  doi={10.1145/3534678.3539198}
}

@inproceedings{veljanovski2024doublelingo,
  author = {Veljanovski, Marko and Wood-Doughty, Zach},
  title = {DoubleLingo: Causal Estimation with Large Language Models},
  booktitle = {Proceedings of the 2024 Conference of the North American Chapter of the Association for Computational Linguistics: Human Language Technologies (Volume 2: Short Papers)},
  pages = {799--807},
  year = {2024}
}

@article{ruan2025calm,
  author = {Ruan, Xinrui and Ma, Xinwei and Wang, Yingfei and Wei, Waverly and Wang, Jingshen},
  title = {Can Language Models Boost the Power of Randomized Experiments Without Statistical Bias?},
  journal = {arXiv preprint arXiv:2510.05545},
  year = {2025}
}

@inproceedings{huynh2025gate,
  author = {Huynh, Nicolas and Piskorz, Julianna and Berrevoets, Jeroen and Ruiz Luyten, Max and van der Schaar, Mihaela},
  title = {Improving Treatment Effect Estimation with LLM-Based Data Augmentation},
  booktitle = {Proceedings of the 1st ICML Workshop on Foundation Models for Structured Data},
  year = {2025}
}

@article{xu2026curl,
  author = {Xu, Jialu and Liang, Mengkun and Liu, Guannan and Mao, Xiaojie and Wu, Junjie},
  title = {Uncertainty-Guided LLM Semantic Augmentation for Heterogeneous Treatment Effect Estimation},
  journal = {arXiv preprint arXiv:2607.26599},
  year = {2026}
}

@article{lin2026illusion,
  author = {Lin, Victoria and Yun, Taedong and Matari{\'c}, Maja and Canny, John and Gretton, Arthur and D'Amour, Alexander},
  title = {The Illusion of Intervention: Your LLM-Simulated Experiment is an Observational Study},
  journal = {arXiv preprint arXiv:2605.20767},
  year = {2026}
}

\end{document}